\documentclass{article}

\PassOptionsToPackage{numbers,round}{natbib}
\usepackage[dblblindworkshop, final]{neurips_2026}
\workshoptitle{Geometric Distributional Deep Learning}

\usepackage[utf8]{inputenc}
\usepackage[T1]{fontenc}
\usepackage{hyperref}
\usepackage{url}
\usepackage{booktabs}
\usepackage{amsmath,amsfonts,amssymb}
\usepackage{graphicx}
\usepackage{microtype}
\usepackage{xcolor}
\usepackage{multirow}
\usepackage{float}
\usepackage{wrapfig}

\title{Taxonomic and Spatial Geometry in Phytoplankton Monitoring Data}
\author{%
  Ane Cathrine Holst Merrild \\
  The Maersk Mc-Kinney Moller Institute \\
  University of Southern Denmark \\
  Sønderborg, Denmark \\
  \texttt{anec@mmmi.sdu.dk} \\
  \And
  Serkan Ayvaz \\
  The Maersk Mc-Kinney Moller Institute \\
  University of Southern Denmark \\
  Sønderborg, Denmark \\
  \texttt{seay@mmmi.sdu.dk} \\
}

\begin{document}
\maketitle

\begin{abstract}
This early-stage study, investigates how geometry-aware metrics and models can support the analysis of phytoplankton monitoring data. We study subsets of 169,015 records from the German Marine Environmental Database. The data naturally exhibit two structures guiding modelling choice: a hierarchical taxonomy over plankton observations and a spatial graph induced by the monitoring stations. We show that Tree-Wasserstein is more robust to variation in taxonomic resolution than a well-established metric for plankton community comparison, Bray-Curtis. We further identify spatial distance-decay in the data and show that graph-based forecasting improves over a local baselines at most stations.
\end{abstract}

\section{Introduction}
Marine ecosystems face increasing climate-related pressures, strengthening the need for improved monitoring. In the Baltic Sea, recent assessments report little overall environmental improvement, with persistent eutrophication and biodiversity degradation \cite{helcom2023}. As eutrophication directly affects phytoplankton development, phytoplankton are widely used as indicators of ecosystem health \cite{helcom2023}.  
Currently, the publicly available Marine Environmental Database (MUDAB) \citep{mudab2026} provides extensive phytoplankton observations, but the data are reported at mixed taxonomic resolutions, sampled irregularly over time, and distributed across spatially related stations. These characteristics motivate geometry-aware methods that preserve the taxonomic and spatial structures of the data.  To quantify development in a plankton community, Bray-Curtis (BC) is an established abundance-based dissimilarity metric \citep{bray1957}, but it does not account for relationships among taxa. Alternatively, Wasserstein distances compare distributions by including hierarchical distances between the elements. In ecology, the idea of using biological structure as the ground geometry is applied through weighted UniFrac that compares abundance distributions along a phylogenetic tree (evolutionary relationships) \citep{lozupone2007}. This can be interpreted as a 1-Wasserstein distance on that tree \citep{evans2012}, while the broader use of Wasserstein and optimal-transport (OT) methods in ecology is still emerging \citep{hung2026}. In marine and ecological settings, \citet{hyun2022} use Wasserstein distance to compare spatial and temporal chlorophyll distributions in oceanographic data, while \citet{hung2026} use OT distances to compare species-interaction networks through mammal food webs. 
In this study, we investigate Tree-Wasserstein (TW) distance to assess its robustness to taxonomic coarsening and explore the spatial structure of the data through graph-based forecasting.

\section{Methods}
\paragraph{Data preprocessing}
MUDAB is a public marine monitoring database operated by the German Federal Institute of Hydrology on behalf of the Federal Environment Agency \citep{mudab2026}. \textit{Abundance} is reported at mixed taxonomic-levels where an AphiaID links observations to the World Register of Marine Species (WoRMS) that defines the taxon-hierarchy \citep{costello2013}. The raw phytoplankton subset contains 169,015 records from 35 stations in 2008-2024. We convert abundance units to $\mathrm{nr}/\mathrm{m}^3$ for standardisation and exclude records in raw counts, or per $\mathrm{m}^2$. We sum across size, sample depth and life-stage, to get the total $\mathrm{nr}/\mathrm{m}^3$ per taxon at a station. The taxon-level abundances are aggregated within calendar months, so the unit of analysis is a station-month community, indexed by $s$. Let $V$ denote the taxonomic nodes and $v\in V$ a single node. Total and relative abundance at $v$ are then given by $a_s(v)$ and 
\begin{equation}
    p_s(v)=\frac{a_s(v)}{\sum_{u\in V}a_s(u)}
\end{equation}
respectively, where $u$ indexes all nodes in $V$. The community is thus represented by
\(\mathbf p_s=(p_s(v_1),\ldots,p_s(v_{|V|}))\). As initial analysis, we select the 10 stations with greatest monthly coverage. Nine are used for the taxonomic resolution experiment because it requires communities with sufficient species-level identification for coarsening and ten are used for the early graph-based forecasting. 

\paragraph{Distance metrics}
BC dissimilarity has been widely used to compare phytoplankton communities across locations, time points, and environmental conditions \citep{cermeno2010,bendtsen2023,levy2025}.
It measures the difference in abundance assigned to corresponding taxa. BC is also applied to relative-abundance community compositions \citep{levy2025}. For calculating the distance between vectors $\mathbf{p}$ and $\mathbf{q}$, BC simplifies to half of the $L_1$ norm:

\begin{equation}
\label{eq:BC}
d_{\mathrm{BC}}(\mathbf{p},\mathbf{q})
=
\frac{1}{2}\sum_{v\in V}|p(v)-q(v)|.
\end{equation}

Thus, any two taxa contribute equally to the dissimilarity, regardless if they belong to similar branches. TW is a hierarchy-aware alternative that defines the transport cost directly on a tree-structured support \citep{le2019}. For each edge $e$ in the WoRMS tree, we compare the total relative abundance contained in the subtree below $e$ for the two communities. The TW distance sums this transport over all edges, here  we apply unit weigths between all parent-child nodes, hence $w_e = 1$ .

\begin{equation} \label{eq:TW}
d_T(\mathbf{p},\mathbf{q})
=
\sum_{e\in E(T)}
w_e
\left|p(\Gamma_e)-q(\Gamma_e)\right|.
\end{equation}

Consequently, abundance assigned to nearby taxa is separated by a shorter path than abundance assigned to distant branches of the taxonomy. Importantly for MUDAB, the formulation permits mass at both internal and leaf nodes, allowing observations reported at different taxonomic ranks to be compared directly.

\paragraph{Mixed-resolution experiment}

\begin{wrapfigure}{r}{0.65\columnwidth}
    \vspace{-1.5em}
    \centering
    \includegraphics[
        width=\linewidth,
        trim={10 5 175 5},
        clip
    ]{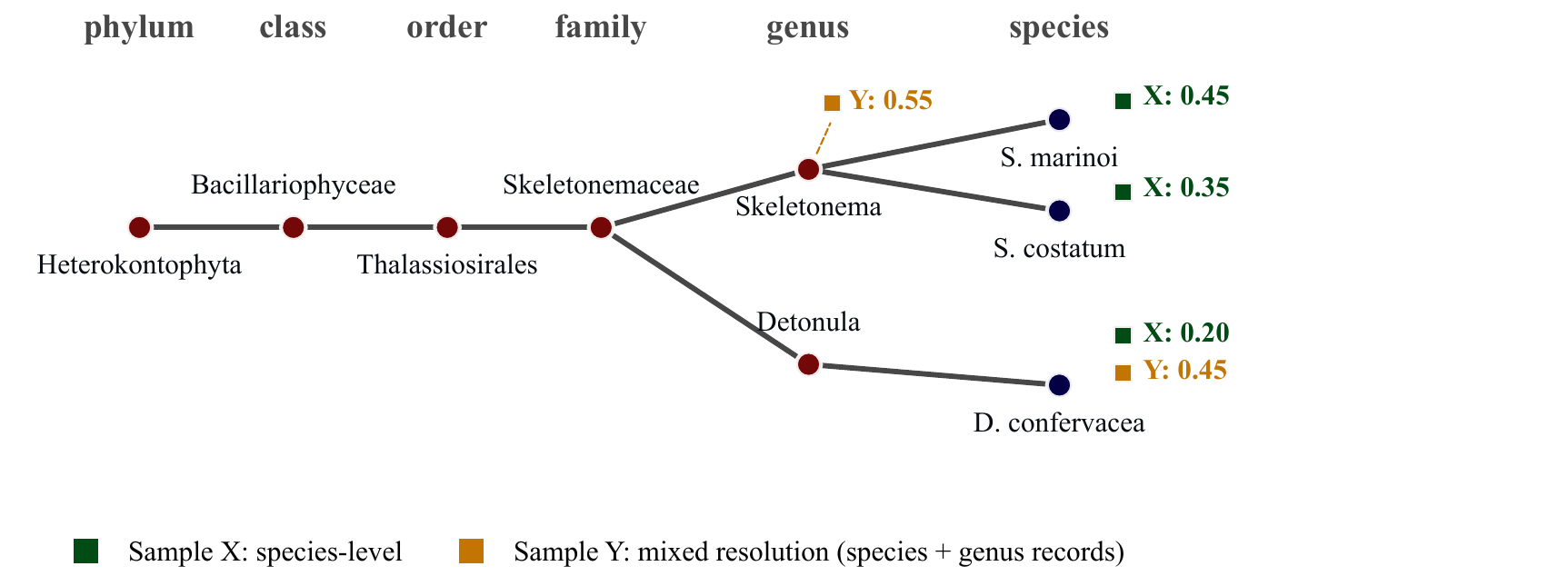}
    \vspace{-1.5em}
    \caption{\footnotesize\textit{Sample~X has species-level records,  Sample~Y has genus and species. This gives
    \(X=(0.45,0.35,0,0.20)\), \(Y=(0,0,0.55,0.45)\), and \(BC(X,Y)=0.80\).
    After coarsening to genus-level, \(X=(0.80,0.20)\) and \(Y=(0.55,0.45)\), reducing \(BC(X,Y) \) to \(0.25\).
    TW sums differences along the hierarchy. Genus-level contributes with
    \( |0.80-0.55| + |0.20-0.45| = 0.50 \), and species-level
    \(0.45+0.35+|0.20-0.45|=1.05\), thus \(TW(X,Y)=1.55\).}}
    \label{fig:mixed_resolution}
    \vspace{-1em}
\end{wrapfigure}

The taxonomic-resolution experiment tests whether relationships between communities are preserved when the same observations are reported at coarser taxonomic ranks. Figure~\ref{fig:mixed_resolution} illustrates that abundance may be assigned to different levels in the tree, for the two samples in comparison. The length of the vectors represent the number of observations in the samples. We retain 74 station-month communities from nine stations with at least 80\% species-level abundance and construct genus- and family-level versions by moving species abundance to the corresponding ancestor nodes (coarsening). For each resolution, we compute all pairwise community distances, giving $\binom{74}{2}=2701$ community pairs. Separately for BC and TW, the pairs are ranked from most similar to most dissimilar. Spearman's correlation $\rho$ then compares the species-level ranking with the ranking after genus- or family-level coarsening. A value of $\rho=1$ means that the relative relationships between communities are fully preserved. We further test whether a coarsened community can retrieve its species-resolved original. In the \emph{species-only} setting, each genus-level query is compared against all 74 species-level communities using each distance metric, and retrieval succeeds if its own original is ranked closest. The \emph{mixed} setting additionally contains genus-level versions of the other 73 communities, testing if community identity can be recovered across taxonomic resolutions.

\paragraph{Spatial Structure experiment}
For the spatial analysis, we use the ten stations to test if nearby stations tend to contain similar phytoplankton communities. For each of the 45 station pairs, we compute the geographic distance and the pair's average similarity across the months where both stations are sampled. We then test across all pairs if lower distance is associated with greater similarity. Next, we test if if including nearby monitoring stations improves next-month prediction of phytoplankton community composition compared to modelling each station independently. Models are trained on observations up to 2017, validated on 2018-2019, and tested on 2020 onward. As baseline, we use a historical seasonal baseline, where $\hat{\mathbf p}_{i,t+1}$ is the mean of all earlier communities observed at station $i$ in the same calendar month as the target $t+1$. The models for comparison are a single-node MLP using only information from station $i$, and a gated residual GNN that incorporates the five nearest neighbors.

Let $\mathbf h^{\mathrm{local}}_{i,t}$ denote the local hidden representation of station $i$ at time $t$, and $\mathcal N_5(i)$ its five nearest neighbours. The neighbour representation $n_{i,t}$ is defined as
\begin{equation}
\mathbf n_{i,t}
=
\sum_{j\in\mathcal N_5(i)}
w_{ij}\mathbf h^{\mathrm{local}}_{j,t},
\qquad
w_{ij}
=
\frac{d_{ij}^{-1}}
{\sum_{k\in\mathcal N_5(i)}d_{ik}^{-1}},
\label{eq:neighbor_aggregation}
\end{equation}
where $d_{ij}$ is the geographic distance between stations $i$ and $j$, such that closer neighbours receive greater weight. The GNN adds this spatial information to the local representation through a global trainable gate,
\begin{equation}
\widetilde{\mathbf h}_{i,t}
=
\mathbf h^{\mathrm{local}}_{i,t}
+
g\,\mathbf n_{i,t},
\qquad
g=\sigma(\alpha),
\label{eq:gated_representation}
\end{equation}

The global gate is parameterized as \(g=\sigma(\alpha)\), where \(\alpha\in\mathbb{R}\) is a trainable scalar and \(\sigma\) is the sigmoid function, constraining \(g\in(0,1)\). The gate is initialized with $0.1$, representing low neighbour influence, and learned jointly with the model under normalized TW loss.

\section{Results}
\paragraph{Mixed resolution}

\begin{wraptable}{r}{0.52\columnwidth}
\vspace{-2.em}
\centering
\caption{Robustness to coarsening. Higher is better.}
\label{tab:taxonomic_resolution}
\footnotesize
\setlength{\tabcolsep}{15pt}
\begin{tabular}{lcc}
\toprule
 & \textbf{BC} & \textbf{TW} \\
\midrule
\multicolumn{3}{l}{\textit{Ranking preservation ($\rho$)}} \\
Species $\rightarrow$ genus  & 0.755 & \textbf{0.994} \\
Species $\rightarrow$ family & 0.744 & \textbf{0.992} \\
\midrule
\multicolumn{3}{l}{\textit{Cross-resolution retrieval}} \\
Species-only, top-1 & 0\% & \textbf{100\%} \\
Mixed, top-1       & 0\% & \textbf{36.5\%} \\
Mixed, top-5       & 0\% & \textbf{51.4\%} \\
\bottomrule
\end{tabular}
\vspace{-0.8em}
\end{wraptable}

Table~\ref{tab:taxonomic_resolution} shows that TW is more stable when the reporting resolution changes. Aggregating species-level communities to genus or family level leaves their pairwise ordering almost unchanged under TW, whereas the ordering changes more under BC. In the species-only gallery, TW retrieves the correct species-level original for all genus-level queries, whereas BC produces no unique top-1 matches in either setting. In the mixed gallery, TW retains 36.5\% unique top-1 and 51.4\% top-5 retrieval. Although these results are expected from the definitions of the two metrics, they empirically confirm the benefit of incorporating taxonomic geometry when characterizing communities reported at different resolutions.

\paragraph{Spatial structure}

\begin{wrapfigure}{r}{0.52\columnwidth}
    \vspace{-0em}
    \centering
    \includegraphics[
        width=\linewidth,
        trim={25 10 20 10},
        clip
    ]{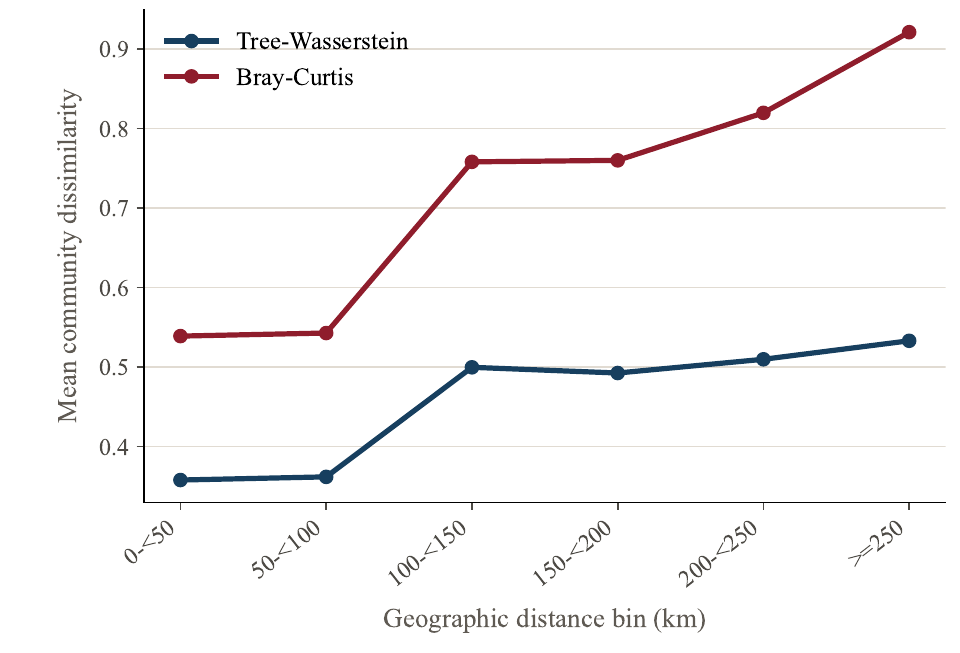}
    \vspace{-1.5em}
    \caption{\footnotesize\textit{TW and BC show an overall increase in dissimilarity with distance, with a steep increase after about \~ 100~km.}}
    \label{fig:spatial_decay}
    \vspace{-1.5em}
\end{wrapfigure}

\begin{figure*}[h!]
    \centering
    \includegraphics[
        width=\textwidth,
        trim={30 20 12 30},
        clip
    ]{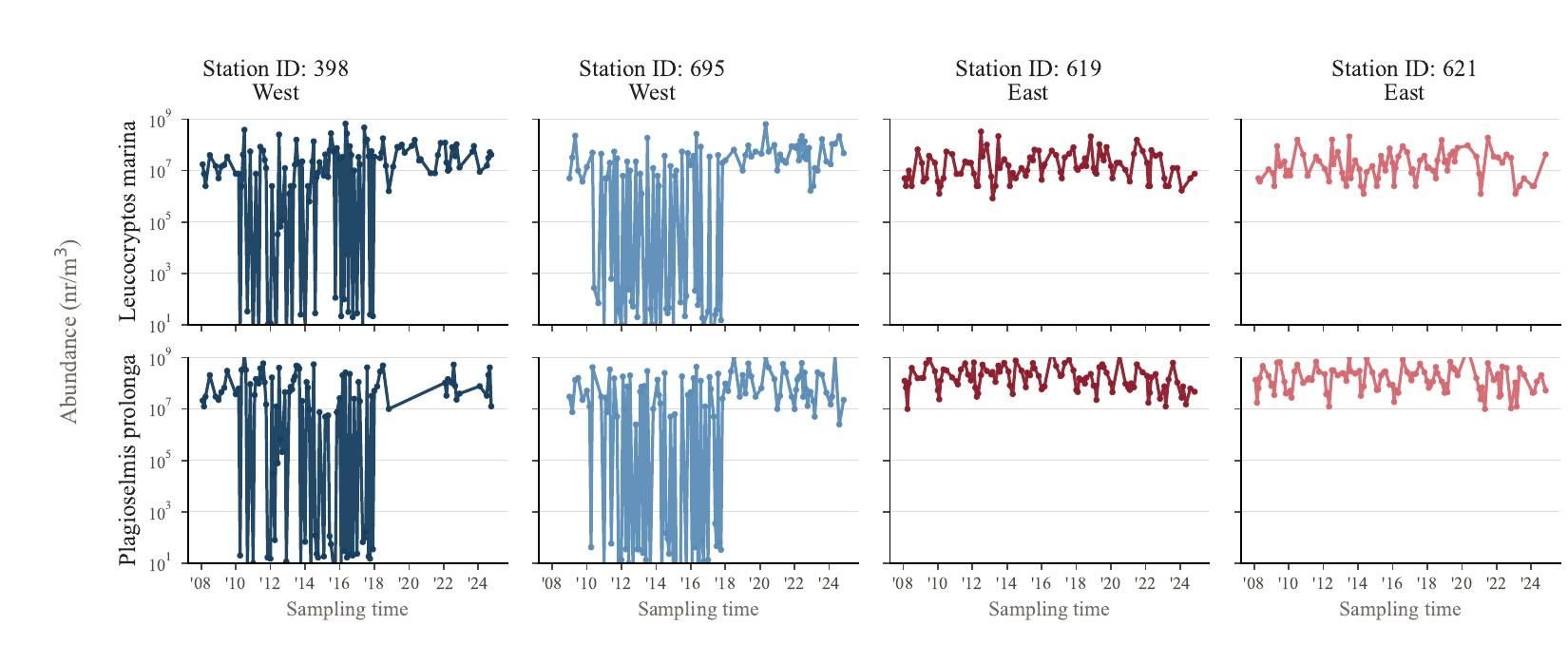}
    \vspace{-2em}
    \caption{\footnotesize\textit{Abundance signals for two plankton species at two station pairs. West stations (398 and 695) are 71.9~km apart, East stations (619 and 621) are 51.1~km apart. The mean distance between east and west is 163~km}}
    \label{fig:spatial_structure}
\end{figure*}

Across all 45 station pairs, community dissimilarity increases with geographic separation for both TW and BC (Figure~\ref{fig:spatial_decay}). The association is moderate and significant for TW ($\rho=0.401$, $p=0.017$) and similar for BC ($\rho=0.430$, $p=0.015$). The binned results show a notable increase in dissimilarity around 100~km. In more than 94\% of the included months, community dissimilarity increased with geographic distance. Figure~\ref{fig:spatial_structure} is an illustration of how equal species have similar abundance in nearby locations.

In the forecasting task, the seasonal baseline and GNN achieve comparable overall performance with normalized TW error 0.33, while the single-node model is slightly higher (0.34). The GNN improves over the single-node model at 9 of 10 stations and over the seasonal baseline at 7 of 10 stations. This discrepancy reflects variation between stations. In particular, the seasonal baseline performs exceptionally well at station 401, with an error of $0.07$ compared with $0.3$ for the GNN, strongly influencing its overall mean. The learned neighbor gate increases to $0.44$ from initialization thus indicating active use of neighbor information. 

\section{Discussion and conclusion}
The experiments indicate that accounting for the structures in MUDAB, is relevant for both community comparison and prediction. The TW-metric allows for mixed-rank observations to be compared without information loss when coarsening to a common rank. The small-scale spatial analysis indicates measurable spatial structure in community composition, although distant stations may have similar compositions, the results suggest that incorporating neighbour information can improve over purely local models, and should be explored deeper in the project going forward, together with further station-level error analysis. As this work forms part of a longer-term EU-funded research initiative, these experiments are initial steps toward more comprehensive geometry-aware modelling of the monitoring system. Future work, will move beyond the baseline models used here and investigate more refined spatial forecasting architectures, where two extensions are particularly relevant. First, learning spatial dependencies from the observed time series, following graph-learning approaches such as MTGNN \cite{wu2020mtgnn}. Second, continuous-time graph models such as TGNN4I \cite{oskarsson2023tgnn4i} could provide a framework for forecasting directly from irregular historical observations at the stations. 

\begin{ack}
The authors declare no competing interests. This work was supported by the Interreg 6a Deutschland-Denmark Programme project RECOVER (grant number 01-2.2-25 1). The computations and AI model evaluations for this work were performed on the Bitten AI Supercomputer through the UCloud platform provided by the eScience Center at SDU. We thank the anonymous reviewers and the area chair for their comments, which improved the paper.
\end{ack}

\end{document}